\documentclass{article}

\usepackage{booktabs}
\usepackage{algorithm}
\usepackage{algpseudocode}
\usepackage{amsmath}
\usepackage{amsfonts}
\usepackage{booktabs}
\usepackage{bbding}
\usepackage[table]{xcolor}   
\usepackage{graphicx}        

\usepackage{enumitem}
\usepackage{multirow}

\usepackage[dvipsnames]{xcolor}

\usepackage[final]{corl_2026} 
\title{\texttt{AUC-CoT}: Action-Uncertainty-Conditioned Chain-of-Thought Reasoning for Vision-Language-Action Models}

\author{
    Sehee Kweon\textsuperscript{*, \Envelope} \\
    Seoul National University \\
    \texttt{seram7@robotics.snu.ac.kr}
    \And
    Wooyul Jung\textsuperscript{*} \\
    Seoul National University \\
    \texttt{wjddnduf5730@snu.ac.kr}
    \And
    Geunhee Kim\textsuperscript{*} \\
    Korea Institute of Science and Technology \\
    \texttt{ghkim@kist.re.kr}
    \AND
    Donghwa Kang \\
    University of Maryland \\
    \texttt{dhkang@umd.edu}
    \And
    Jiwon Mun \\
    POSTECH \\
    \texttt{jwmun@postech.ac.kr}
    \And
    Byoung-Tak Zhang \\
    Seoul National University \\
    \texttt{btzhang@snu.ac.kr}
    \And
    Frank C. Park\textsuperscript{\Envelope} \\
    Seoul National University \\
    \texttt{fcp@snu.ac.kr}
    \AND
    Ali Pesaranghader\textsuperscript{$\dagger$} \\
    LG Electronics, Toronto AI Lab \\
    \texttt{ali.pesaranghader@lge.com}
    \And
    Alexander W. Olson \\
    University of Toronto \\
    \texttt{alex.olson@utoronto.ca}
}

\begin{document}
\maketitle
{\renewcommand{\thefootnote}{}\footnotetext{\textsuperscript{*}Equal contribution \quad \textsuperscript{\Envelope}Corresponding author \quad \textsuperscript{$\dagger$}Industry Advisor}}


\begin{abstract}
Recent work has explored augmenting Vision-Language-Action (VLA) models with Chain-of-Thought (CoT) reasoning to improve robotic manipulation by generating intermediate deliberative representations prior to action prediction. While CoT can improve task performance, it also introduces significant inference overhead and may even degrade performance in simple or unambiguous situations where direct action prediction is sufficient. This raises a practical question for closed-loop robot control: \emph{When is reasoning necessary before acting?}
To address this, we propose \textbf{A}ction-\textbf{U}ncertainty-\textbf{C}onditioned Chain-of-Thought (\texttt{AUC-CoT}), a training-free, inference-time framework for token-based VLA models that invokes CoT reasoning based on action uncertainty. A key challenge is measuring uncertainty over tokenized actions. Unlike language tokens, action tokens are discretized values of continuous motions, yet existing measures such as entropy treat them as unordered categories. We therefore propose \textit{Action-Uncertainty Metric}, which incorporates distances between action bins to capture ambiguity between meaningfully different actions. CoT reasoning is triggered only when the resulting 
action-uncertainty score
exceeds a threshold; otherwise, the model executes the action directly.
Empirical results on four tasks of the LIBERO benchmark show that (i) \texttt{AUC-CoT} preserves or improves task success while reducing inference latency by more than $79$\%, and (ii) our {Action-Uncertainty Metric} identifies decision-critical moments more accurately than entropy.
\end{abstract}



\section{Introduction}

VLAs show strong promise as generalist robot policies by connecting visual observations and language instructions to low-level robot actions~\citep{rt223, openvla24}. While standard VLA policies typically predict actions directly from visual and text inputs without explicit deliberation, this can limit performance in tasks requiring ambiguity resolution, subgoal inference, or spatial reasoning~\citep{cotvla25}. Recent approaches have incorporated Chain-of-Thought (CoT) reasoning before action generation, improving task success and generalization~\citep{ecot24, cotvla25, free25, dtvla25, thinkact25, acotvla26}. However, CoT reasoning at every control step introduces substantial inference overhead and can even hurt performance in basic situations~\citep{fastECoT25, ecotLite25}.  
%
This has motivated adaptive reasoning strategies that preserve reasoning benefits while avoiding unnecessary computation at every control step. Existing methods regulate reasoning through switching policies, gating modules, or external verifiers~\citep{onetwovla25, streamvla26, choi2026scale}. However, separately learned triggers make these decisions implicit and hard to interpret, while adding training and inference overhead.

To address these limitations, we propose \texttt{AUC-CoT}, a training-free framework that triggers CoT only when uncertainty exceeds a threshold. Our key intuition is that uncertainty can serve as an inference-time signal for when reasoning is needed: moments requiring significant deliberation---such as the beginning of a task, subgoal transitions, delicate manipulation steps, or choices between meaningfully different actions---tend to induce higher uncertainty in the model's action prediction. As supported by our qualitative analysis in Section~\ref{subsec:qualitative_analyses}, these decision-critical states are where CoT can help resolve ambiguity by exposing intermediate goals or spatial relations, while confident states can be handled by the base policy
directly. Because the gating decision is computed from the base model's action uncertainty, \texttt{AUC-CoT} can be used with different CoT models on top of the same base policy, enabling the benefits of expensive reasoning models without invoking them at every 
step.

A central challenge is how to measure uncertainty in tokenized action spaces. 
Current VLA uncertainty methods largely rely on confidence measures adapted from 
language models~\citep{demo25,Valle2025VLAUncertainty,karli2025ask}.
However, unlike language tokens, action tokens correspond to discretized values of continuous robot motions, where neighboring bins may produce nearly identical movements while distant bins can lead to substantially different actions. We introduce \textit{Action-Uncertainty Metric}, which leverages the action space structure of discretized actions by incorporating distances between action bins. This allows our metric to better capture ambiguity between meaningfully different actions, rather than local variation among nearby action tokens. 

\begin{figure}[t] 
    \centering
    \includegraphics[width=\textwidth]{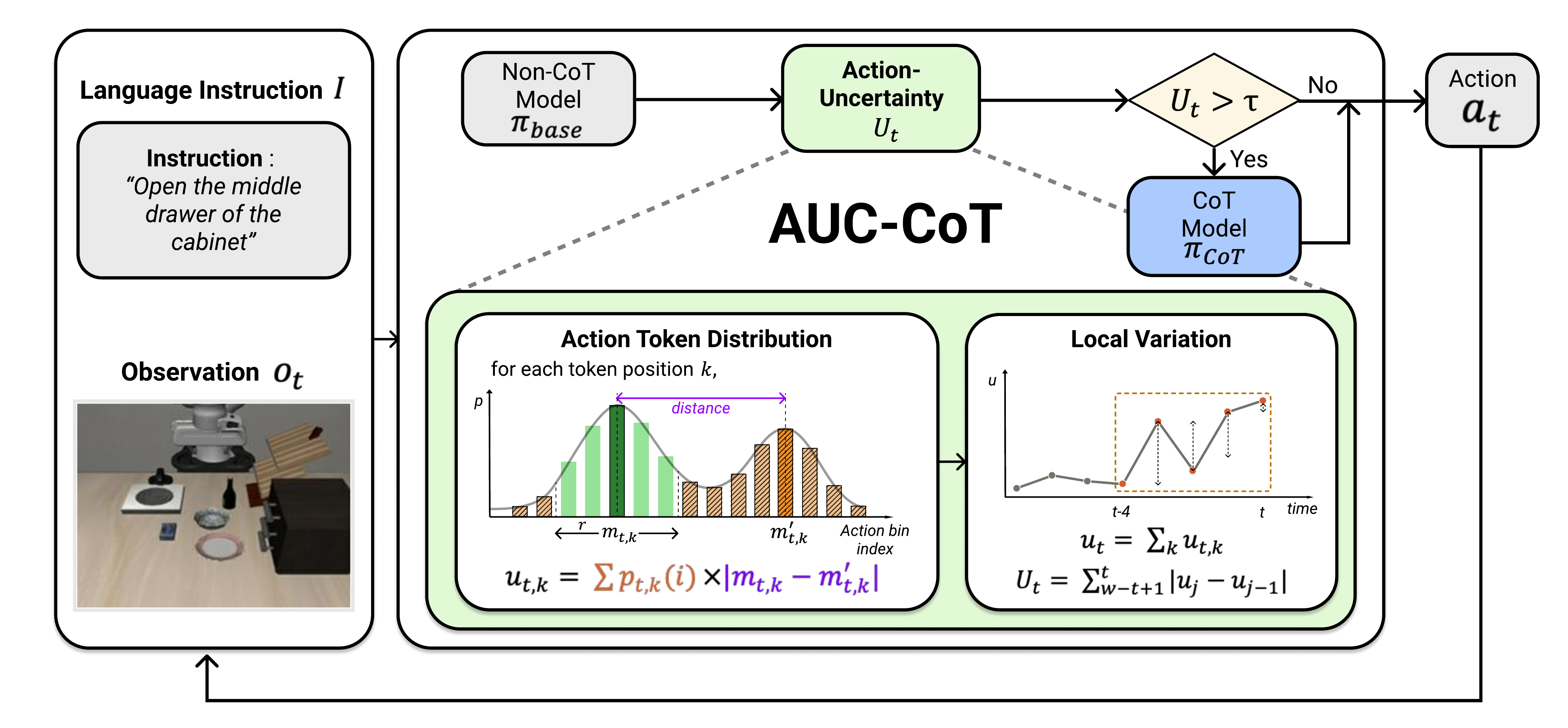}
    \caption{
    \textbf{Overview of \texttt{AUC-CoT}.}
    Given an instruction $I$ and an observation $o_t$, \texttt{AUC-CoT} computes \textit{Action-Uncertainty} score from the action token distribution and takes the local variation of this uncertainty to obtain the temporal gating score $U_t$, which controls CoT invocation. If $U_t>\tau$, the reasoning is reset to the base prompt so that the model generates CoT reasoning at step $t+1$; otherwise, the cached reasoning is reused.
    }
    \label{main_figure}
\end{figure}

Our experiments demonstrate that \texttt{AUC-CoT} enables efficient adaptive reasoning across simulated benchmarks without additional training or architectural modifications. Compared with CoT models, \texttt{AUC-CoT} reduces reasoning frequency and inference overhead while preserving or improving task success rate. We further show that our \textit{Action-Uncertainty Metric} identifies decision-critical moments more effectively than entropy, supporting our hypothesis that uncertainty can signal when CoT reasoning is needed. Finally, in the two-model setting, \texttt{AUC-CoT} can pair a base policy with different CoT models, showing that uncertainty gating provides a practical way to benefit from expensive reasoning models without excessive latency.

Our main contributions are as follows:
\begin{itemize}[noitemsep, topsep=2pt, leftmargin=1cm]
    \item We propose \texttt{AUC-CoT}, a training-free uncertainty-conditioned CoT framework that selectively invokes reasoning at uncertain control steps, improving the success--efficiency trade-off while reducing inference latency by more than $79$\%.

    \item We propose \textit{Action-Uncertainty Metric}, a VLA-specific metric for tokenized robot actions that accounts for action space geometry, and show that it identifies decision-critical moments more effectively than entropy.

    \item We demonstrate that \texttt{AUC-CoT} can pair a base policy with different CoT models in the two-model setting, providing a practical way to use expensive reasoning models while keeping latency close to the faster base policy.
\end{itemize}


\section{Related Work}

\paragraph{VLAs and CoT Reasoning.}
VLAs adapt pretrained vision-language backbones to robotic control by fine-tuning them on robot demonstrations, enabling action prediction conditioned on visual observations and language instructions~\citep{rt123, rt223, octo24, openvla24, pi024, pi0525, openvlaoft25, longvla25, fast25}.
Recent research incorporates Chain-of-Thought (CoT) reasoning into VLA policies to provide intermediate deliberation before action prediction~\citep{ecot24, free25, cotvla25, thinkact25, lee2025molmoact, dtvla25, zhang2026dreamvla, tan2026action, peng2025counterfactual, acotvla26}.
These approaches improve task success and generalization, but typically apply reasoning broadly across control steps, resulting in additional inference overhead~\citep{ecot24, cotvla25, acotvla26, fastECoT25}.

\paragraph{Adaptive Reasoning in VLAs.}
To reduce the inference overhead of reasoning throughout execution, recent work explores adaptive reasoning strategies that dynamically decide when or how often to reason. Existing approaches include token-gated invocation~\citep{onetwovla25,streamvla26,choi2026scale,peng2025counterfactual,tan2026action}, reinforcement learning-based activation~\citep{autovla26}, and self-distillation~\citep{ac2vla26}. However, these methods often introduce additional modules, architectural changes, or specialized training pipelines. In contrast, our approach gates reasoning directly from the policy's predictive uncertainty, providing a training-free alternative without architectural modification.

\paragraph{Uncertainty in VLAs.}
Uncertainty estimation has been widely studied in LLMs and VLMs to assess model confidence, improve calibration, and detect hallucinated outputs~\citep{Geng2024SurveyConfidence, zhang2024edt, zhu2024hot, nguyen2025turning, basu2020mirostat, kang2026scalable}, and has also been used to selectively activate CoT reasoning~\citep{Zhu2025UnCertCoT}. However, these methods measure uncertainty over language tokens, which are treated as unordered categories.
Recent VLA research has adapted such signals for downstream purposes, including entropy-guided demonstration acceleration~\citep{demo25}, failure detection~\citep{gu2025safemultitaskfailuredetection}, execution-quality evaluation, confidence calibration, and adaptive test-time execution~\citep{Valle2025VLAUncertainty, Zollo2025VLACalibration, karli2025ask, xiao2025ava}. These works show that uncertainty provides useful information about policy behavior, but most rely on generic token probabilities, entropy, internal features, or trajectory-level instability, which do not explicitly capture the geometry of tokenized action spaces.
In contrast, our \textit{Action-Uncertainty Metric} incorporates distances between discretized action bins, so that it reflects ambiguity between meaningfully different actions rather than local variation among nearby action tokens.

\section{Methodology}

Our goal is to reduce unnecessary CoT reasoning while preserving its benefits at critical moments in closed-loop robot control. To this end, we propose \texttt{AUC-CoT} (Action-Uncertainty-Conditioned CoT), a training-free inference-time framework for token-based VLA models. As shown in Figure~\ref{main_figure}, \texttt{AUC-CoT} first obtains a direct action prediction and estimates uncertainty from the resulting action token distribution. If uncertainty is low, the policy executes the generated action or reuses existing high-level reasoning; if uncertainty is high, CoT reasoning is invoked for the subsequent control step. This 
reduces redundant deliberation while preserving CoT for uncertain actions.

\subsection{Preliminaries}

We consider an autoregressive token-based VLA policy $\pi_\theta$ that, at each time step $t$, receives a visual observation $o_t$ and language instruction $I$, and predicts a continuous robot action discretized into a sequence of $K$ action tokens $a_t = (a_{t,1}, \dots, a_{t,K})$, where each token is selected from an action vocabulary $\mathcal{V}$. The policy factorizes the action-token sequence as
\begin{equation}
\pi_\theta(a_t \mid o_t, I)
= \prod_{k=1}^{K} \pi_\theta(a_{t,k} \mid o_t, I, a_t^{<k}),
\end{equation}
where $a_t^{<k}$ denotes the previously generated action tokens at the same control step.
At each token position $k$, the model outputs a logit vector $\ell_{t,k} \in \mathbb{R}^{|\mathcal{V}|}$ over the action vocabulary. We convert this logit vector into an action token distribution $p_{t,k} = \mathrm{softmax}(\ell_{t,k})$, from which the action token $a_{t,k}$ is selected.


\subsection{Action-Uncertainty Metric}
\label{subsec:action-aware-uncertainty}

We assume the commonly used binning-based action tokenization scheme, where each continuous action dimension is independently discretized into ordered bins and represented as action tokens~\citep{rt223, openvla24}. Since the bin order preserves the ordering of the underlying continuous action dimension, we use index distance $|i-j|$ as a simple proxy for action space deviation. This treats nearby bins as similar actions and distant bins as larger deviations from the primary action.

For each token position $k$ at time step $t$, let
\begin{equation}
m_{t,k} = \arg\max_{i\in \mathcal{V}} p_{t,k}(i),
\qquad
m'_{t,k} = \arg\max_{i\in \mathcal{V},\, |i - m_{t,k}| > r} p_{t,k}(i),
\end{equation}
where $m_{t,k}$ is the primary action bin and $m'_{t,k}$ is the highest-probability action bin outside a local radius $r$ around $m_{t,k}$.

Given these definitions, we define the \textit{Action-Uncertainty Metric} by measuring both the probability mass outside the local neighborhood of the primary action bin and the distance of the strongest competing action hypothesis. For each token position $k$, the token-level uncertainty $u_{t,k}$ and timestep-level uncertainty $u_t$ are defined as
\begin{equation}
\begin{aligned}
u_{t,k}
&=
\left(
\sum_{i \in \mathcal{V}}
p_{t,k}(i)
\mathbf{1}\!\left\{|i - m_{t,k}| > r\right\}
\right)
|m_{t,k}-m'_{t,k}|, 
\qquad
u_t = \sum_{k=1}^{K} u_{t,k}.
\end{aligned}
\label{eq:action_aware_uncertainty}
\end{equation}
The inner summation in $u_{t,k}$ measures probability mass assigned away from the primary mode, where lower mass indicates higher confidence in the chosen action. The distance term $|m_{t,k}-m'_{t,k}|$ scales this mass by how far the strongest competing action-bin hypothesis lies from the primary action bin. Thus, a high $u_t$ indicates uncertainty over meaningfully different physical actions rather than harmless ambiguity among nearby bins. We use $u_t$ as our uncertainty score for CoT gating.

\subsection{Uncertainty-Conditioned Policy}
\label{subsec:uncertainty_gated_policy}

We apply the proposed \textit{Action-Uncertainty Metric} to decide whether to invoke new CoT reasoning during closed-loop control. At each control step, an instantaneous uncertainty score $u_t$ is computed from the resulting action token distribution, and converts recent uncertainty values into the temporal gating score $U_t$. If $U_t$ exceeds a threshold, the policy generates a new CoT reasoning trace for the subsequent control step; otherwise, it proceeds without generating new reasoning. This can be implemented either by switching between a non-CoT baseline model and a CoT model, or by reusing previous reasoning within a single autoregressive VLA model.

Rather than triggering CoT from the instantaneous uncertainty value $u_t$ alone, we define the final gating score $U_t$ using a \emph{local variation} (LV) score, which captures short-horizon volatility in the uncertainty signal. At control step $t$, given uncertainty values from the initial step $0$ to the current step $t$, we compute LV over the most recent $n_t=\min(t+1,w)$ values:
\[
U_t
=
\mathrm{LV}_t(u_{t-n_t+1:t}) =
\begin{cases}
0, & t=0,\\[3pt]
\frac{1}{n_t-1}
\sum_{j=t-n_t+2}^{t}
\left|u_j-u_{j-1}\right|, & t>0,
\end{cases}
\quad
n_t = \min(t+1,w).
\]
\label{eq:local_variation}

This score computes the average absolute difference between consecutive uncertainty values within the window. A high $U_t$ indicates short-horizon instability in the uncertainty signal, allowing the policy to detect temporally unstable decision regions where direct action prediction may be less reliable.

This procedure reduces latency because new reasoning tokens are generated only near uncertain or unstable decision regions. The threshold $\tau$ controls the CoT ratio,
$\rho_{\mathrm{CoT}} = \frac{1}{T}\sum_{t=1}^{T} \mathbb{I}[U_t > \tau],$
where $T$ is the episode length. Lower thresholds increase reasoning frequency and approach always-on CoT, whereas higher thresholds reduce reasoning and approach the direct VLA policy.
We use local variation rather than accumulated total variation or mean uncertainty because it is insensitive to episode length while remaining responsive to rapid changes in policy confidence.
Full algorithms are available in the Appendix~\ref{sec:algorithm}.

\subsection{One-Model and Two-Model Inference Settings}
\label{subsec:one_two_model_inference}

\texttt{AUC-CoT} can be instantiated in two inference settings.
Both settings use the same uncertainty metric $u_t$ and temporal gating score $U_t$, but differ in how direct and CoT inference are implemented.

In the \textbf{one-model setting}, a single CoT-capable model is used throughout execution.
At each control step, the model predicts an action under the current reasoning context, computes the instantaneous \textit{Action-Uncertainty} score $u_t$ from the resulting action distribution, and obtains the temporal gating score $U_t$ from recent uncertainty values.
If $U_t > \tau$, the reasoning context is reset to the base reasoning prompt $r_0$, causing the model to generate a new CoT trace at the next control step.
Otherwise, the model reuses the existing reasoning context without generating a new CoT trace.
This setting requires only one model, but its latency reduction comes mainly from avoiding new CoT generation rather than from a faster base policy.

In the \textbf{two-model setting}, \texttt{AUC-CoT} uses separate non-CoT and CoT models.
The non-CoT model $\pi_{\mathrm{base}}$, a token-based VLA, first predicts a direct action and provides the action token distribution used to compute $u_t$ and $U_t$.
If $U_t > \tau$, the CoT model $\pi_{\mathrm{CoT}}$ is invoked and its action is executed; otherwise, \texttt{AUC-CoT} executes the direct action.
Since gating depends only on the base model's uncertainty, $\pi_{\mathrm{CoT}}$ can in principle be any CoT-capable policy, including token-based or diffusion-based models.
This setting gives larger latency gains because the faster non-CoT model handles confident steps by default, at the cost of increased memory usage from loading both models.

\section{Experiments} 

We evaluate whether \texttt{AUC-CoT} can use action uncertainty to decide when CoT reasoning should be invoked during closed-loop robot control. Our experiments address three research questions:
\textbf{RQ1:} Compared with full-CoT and conditioned-CoT baselines, can \texttt{AUC-CoT} reduce redundant reasoning and inference latency while maintaining or improving task success? (Sec.~\ref{subsec:results} and~\ref{subsec:success_efficiency_tradeoff})
\textbf{RQ2:} Is \textit{Action-Uncertainty Metric} a more effective gating signal than generic uncertainty measures such as entropy? (Sec.~\ref{subsec:results} and~\ref{subsec:qualitative_analyses})
\textbf{RQ3:} Do the CoT invocations of \texttt{AUC-CoT} align with decision-critical control phases, supporting the hypothesis that action uncertainty indicates when reasoning is useful? (Sec.~\ref{subsec:qualitative_analyses})

\paragraph{Benchmarks.}
We use the LIBERO benchmark suites~\citep{liu2023libero} for our experiments. Following standard VLA evaluation protocols, we report success rates on four task groups: LIBERO-Spatial, LIBERO-Object, LIBERO-Goal, and LIBERO-Long. These groups evaluate spatial reasoning, object-centric manipulation, goal-conditioned execution, and long-horizon task composition, respectively.

\paragraph{Experimental Setup.}
We evaluate both inference settings defined in Section~\ref{subsec:one_two_model_inference}. In the one-model setting, ECoT~\citep{ecot24} serves as the single model for both action prediction and CoT generation. In the two-model setting, OpenVLA~\citep{openvla24} serves as the non-CoT model, and the CoT model is either ECoT or DeepThinkVLA~\citep{dtvla25}. We denote these variants as \textbf{AUC-CoT} (ECoT as the CoT model) and \textbf{AUC-CoT+} (DeepThinkVLA as the CoT model). Following the standard LIBERO protocol, we evaluate 50 episodes per task and report the average success rate, the CoT ratio $\rho_{\mathrm{CoT}}$ (the fraction of control steps that invoke CoT), and the average inference latency in ms per control step, measured on [GPU]. For the threshold sweep, we use the two-model \texttt{AUC-CoT} setting on LIBERO-Goal with 20 episodes per task.

\paragraph{Baseline Methods.}
We organize baselines along two dimensions: the VLA \emph{model} and the CoT \emph{invocation strategy} that determines when reasoning is performed.

\textit{Models.}
\begin{itemize}[noitemsep, leftmargin=1cm]
    \item \textbf{OpenVLA}~\citep{openvla24} is a direct-action VLA policy that predicts robot actions without explicit CoT reasoning.
    \item \textbf{ECoT}~\citep{ecot24} generates an embodied CoT trace before action prediction.
    \item \textbf{Fast-ECoT}~\citep{fastECoT25} is a variant of ECoT that generates CoT reasoning in parallel and caches reasoning traces for subsequent action predictions, reducing inference latency while maintaining task success.
    \item \textbf{DeepThinkVLA}~\citep{dtvla25} is a CoT-based VLA with a hybrid-attention decoder that generates CoT autoregressively and then decodes actions in parallel. For a fair comparison with step-wise gating, we use a chunk size of 1.
\end{itemize}

\textit{CoT Invocation Strategies.}
\begin{itemize}[noitemsep, leftmargin=1cm]
    \item \textbf{No CoT} never invokes reasoning ($\rho_{\mathrm{CoT}}=0$), as in OpenVLA.
    \item \textbf{Full CoT} invokes reasoning at every control step ($\rho_{\mathrm{CoT}}=1$), as in ECoT, Fast-ECoT, and DeepThinkVLA.
    \item \textbf{Fixed-Interval} invokes CoT reasoning once every five control steps, independent of uncertainty ($\rho_{\mathrm{CoT}}\approx 0.2$). In the one-model setting, this corresponds to ECoT (5-Step) from the ECoT paper, where the generated reasoning context is reused between updates.
    \item \textbf{Entropy-Conditioned} uses the same temporal gating and threshold calibration as \texttt{AUC-CoT}, but replaces \textit{Action-Uncertainty} with entropy over the action token distribution.
\end{itemize}

\paragraph{Gating and Threshold Calibration.}
For both entropy-conditioned CoT and \texttt{AUC-CoT}, we use the temporal gating score $U_t$ defined in Section~\ref{subsec:uncertainty_gated_policy}, with the window size fixed to $w=5$. CoT reasoning is invoked when $U_t > \tau$. We select $\tau$ using 20 calibration rollouts per task before final evaluation. Specifically, we run the non-CoT model, compute $U_t$ at each step, truncate the uncertainty traces to the average rollout length, and set $\tau$ to the empirical 80-th percentile of the pooled scores across rollouts and time steps. This makes approximately the top $20\%$ most uncertain calibration steps trigger CoT reasoning.

\begin{table}[t]
    \centering
    \caption{LIBERO results of \texttt{AUC-CoT} for ECoT-based methods. Success rates are averaged over 50 episodes per task, and all methods predict one action per step (chunk size 1). Latency is measured in ms/step. Best results are shown in \textbf{bold}, and second-best results are \underline{underlined}.}
    \label{tab:libero}
    \resizebox{0.925\textwidth}{!}{%
    \begin{tabular}{l|cccc|c|c|c}
        \toprule
        Method & Spatial & Object & Goal & Long & Avg. & CoT Ratio & Latency \\
        \midrule
        OpenVLA
        & 0.812 & 0.700 & 0.752 & 0.496
        & 0.690 & 0.0 & \textbf{287} \\

        ECoT
        & 0.858 & 0.880 & 0.756 & 0.666
        & 0.790 & 1.0 & 6070 \\

        Fast-ECoT
        & 0.842 & 0.844 & 0.818 & 0.656
        & 0.790 & 1.0 & 2138 \\

        \midrule
        \multicolumn{8}{l}{\textit{One-Model Setting}} \\

        Fixed-Interval (5-Step)
        & 0.844 & 0.892 & 0.781 & 0.648
        & 0.791 & 0.2 & 4270 \\

        Entropy-Conditioned
        & 0.850 & 0.850 & 0.786 & \textbf{0.684}
        & 0.793 & $\sim$0.2 & 3973 \\

        \rowcolor{gray!12}
        \textbf{AUC-CoT (Ours)}
        & 0.868 & 0.884 & \textbf{0.832} & \underline{0.682}
        & \textbf{0.817} & $\sim$0.3 & 4322 \\

        \midrule
        \multicolumn{8}{l}{\textit{Two-Model Setting}} \\

        Fixed-Interval (5-Step)
        & \textbf{0.885} & \underline{0.894} & \underline{0.829} & 0.660
        & \textbf{0.817} & 0.2 & 1392 \\

        Entropy-Conditioned
        & 0.866 & 0.868 & 0.810 & 0.622
        & 0.792 & $\sim$0.2 & 1453 \\

        \rowcolor{gray!12}
        \textbf{AUC-CoT (Ours)}
        & \underline{0.878} & \textbf{0.902} & 0.814 & 0.620
        & \underline{0.804} & $\sim$0.2 & \underline{1297} \\

        \bottomrule
    \end{tabular}%
    }
\end{table}

\begin{table}[t]
    \centering
    \caption{LIBERO results of \texttt{AUC-CoT} with the DeepThinkVLA backbone~\citep{dtvla25}. Success rates are averaged over 50 episodes per task, and all methods predict one action per step (chunk size 1). Latency is measured in ms/step. Best results are shown in \textbf{bold}.}
    \label{tab:dtvla}
    \resizebox{0.925\textwidth}{!}{%
    \begin{tabular}{l|cccc|c|c|c}
        \toprule
        Method & Spatial & Object & Goal & Long & Avg. & CoT Ratio & Latency \\
        \midrule
        DeepThinkVLA
        & \textbf{0.948} & 0.812 & 0.878 & 0.484
        & 0.781 & 1.0 & 475 \\

        \rowcolor{gray!12}
        \textbf{AUC-CoT+ (Ours)}
        & 0.886 & \textbf{0.926} & \textbf{0.888} & \textbf{0.718}
        & \textbf{0.855} & $\sim$0.2 & \textbf{337} \\

        \bottomrule
    \end{tabular}%
    }
\end{table}

\subsection{Results}
\label{subsec:results}

Table~\ref{tab:libero} compares \texttt{AUC-CoT} with a non-CoT baseline (OpenVLA), full-CoT baselines (ECoT and Fast-ECoT), and conditioned-CoT baselines (Fixed-Interval and Entropy-Conditioned) on LIBERO. \texttt{AUC-CoT} runs CoT on only a subset of control steps and achieves higher success than full CoT.

In the one-model setting, \texttt{AUC-CoT} achieves the highest average success rate, $0.817$ compared with $0.790$ for ECoT, while running CoT on about $30\%$ of control steps. In the two-model setting, a faster non-CoT model handles confident steps, which reduces latency further. With ECoT as the CoT model, \texttt{AUC-CoT} reaches $0.804$ success at $\rho_{\mathrm{CoT}}\approx 0.2$ and $1297$~ms/step. This cuts latency by $79\%$ relative to ECoT and is also faster than Fast-ECoT ($2138$~ms/step).

Table~\ref{tab:dtvla} reports results with the DeepThinkVLA backbone. \texttt{AUC-CoT+} reaches $0.855$ average success at $\rho_{\mathrm{CoT}}\approx 0.2$, compared with $0.781$ for DeepThinkVLA, which runs CoT at every step, while reducing latency from $475$ to $337$~ms/step.

\subsection{Success--Efficiency Trade-off} 
\label{subsec:success_efficiency_tradeoff}

\begin{figure}[t]
    \centering
    \begin{minipage}[t]{0.49\textwidth}
        \centering
        \includegraphics[width=\linewidth]{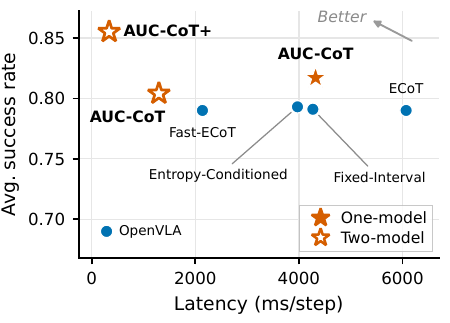}
    \end{minipage}
    \hfill
    \begin{minipage}[t]{0.49\textwidth}
        \centering
        \includegraphics[width=\linewidth]{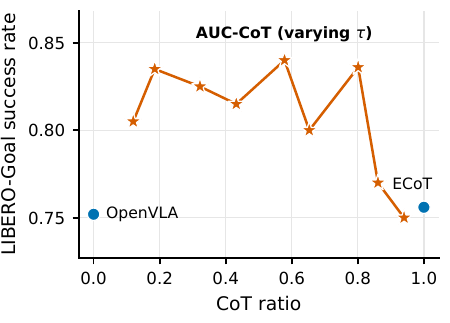}
    \end{minipage}
    \caption{
    \textbf{Success--efficiency trade-offs.}
    \textbf{Left:} Average success rate on LIBERO versus per-step latency, from Tables~\ref{tab:libero} and~\ref{tab:dtvla}.
    Conditioned baselines (Fixed-Interval, Entropy-Conditioned) use the one-model setting.
    Hollow stars mark \texttt{AUC-CoT} in the two-model setting; \texttt{AUC-CoT+} uses DeepThinkVLA as the CoT model.
    In both settings, \texttt{AUC-CoT} achieves higher success than ECoT at lower latency.
    \textbf{Right:} LIBERO-Goal success rate of two-model \texttt{AUC-CoT} versus CoT ratio as the threshold $\tau$ varies, with 20 episodes per task; OpenVLA and ECoT are from Table~\ref{tab:libero}.
    }
    \label{fig:tradeoff_analysis}
\end{figure}

Figure~\ref{fig:tradeoff_analysis} (Left) plots average success against per-step latency.
In the one-model setting, \texttt{AUC-CoT} reaches $0.817$ at $4{,}322$~ms/step.
The conditioned baselines run at similar latency but reach lower success: Fixed-Interval $0.791$ and Entropy-Conditioned $0.793$.
ECoT, which reasons at every step, reaches $0.790$ at $6{,}070$~ms/step.
The two-model setting reduces latency further because the base policy handles low-uncertainty steps: \texttt{AUC-CoT} runs at $1{,}297$~ms/step, $79\%$ below ECoT, with $0.804$ success.
It also outperforms Entropy-Conditioned ($0.792$), which uses the same gating and calibration; since both methods invoke CoT on about $20\%$ of steps, this suggests that the gain comes from \emph{when} reasoning is triggered rather than how often.
Fixed-Interval reaches slightly higher success in this setting ($0.817$) but at higher latency ($1{,}392$~ms/step).
\texttt{AUC-CoT+} achieves the highest success ($0.855$) at $337$~ms/step, within $50$~ms of OpenVLA.

Figure~\ref{fig:tradeoff_analysis} (Right) varies $\tau$ on LIBERO-Goal.
For CoT ratios from $0.12$ to $0.80$, \texttt{AUC-CoT} stays between $0.80$ and $0.84$, above OpenVLA ($0.752$) and ECoT ($0.756$).
Higher CoT ratios do not improve success: above $0.85$, success drops to $0.750$--$0.770$, close to ECoT, suggesting that most control steps do not require new CoT reasoning.

\subsection{Qualitative Analysis of CoT Triggering}
\label{subsec:qualitative_analyses}
\begin{figure}[t] 
    \centering
    \includegraphics[width=\textwidth]{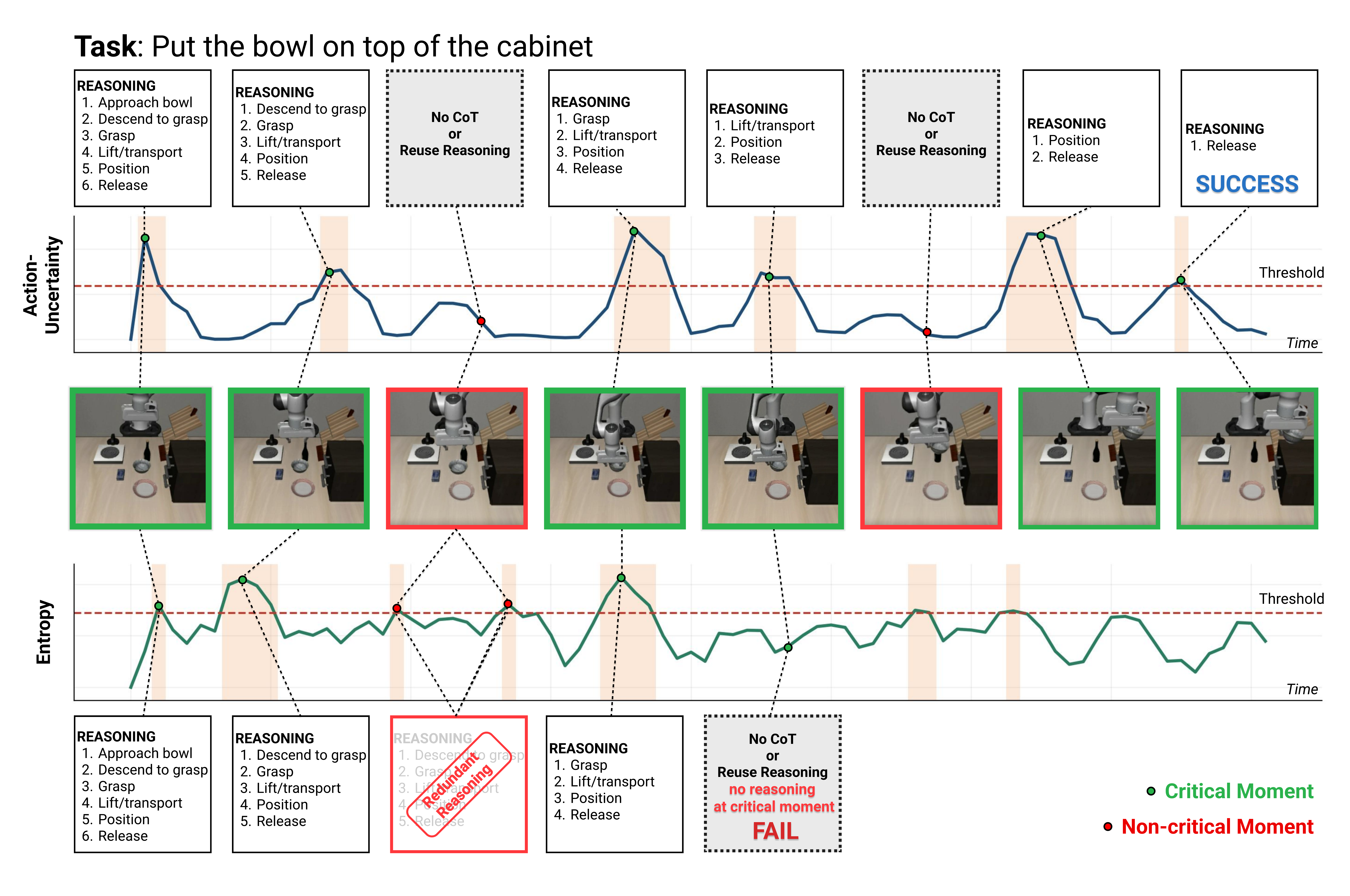}
    \caption{
    \textbf{Qualitative example of CoT triggering.}
    We compare \textit{Action-Uncertainty Metric} and entropy-based gating on a representative LIBERO-Goal task, \textit{put the bowl on top of the cabinet}. The top trajectory shows that \textit{Action-Uncertainty Metric} invokes CoT around decision-critical phases such as approaching, grasping, transporting, positioning, and releasing the bowl, while skipping CoT or reusing existing reasoning during stable intermediate motions. In contrast, entropy-based gating can trigger redundant reasoning at non-critical moments and miss critical moments where CoT is needed. Green markers indicate critical moments, and red markers indicate non-critical moments.
    }
    \label{main_figure2}
\end{figure}

Figure~\ref{main_figure2} illustrates the CoT triggering behavior of \texttt{AUC-CoT} on a representative LIBERO-Goal task, \textit{put the bowl on top of the cabinet}. \textit{Action-Uncertainty Metric} increases around decision-critical phases, such as approaching, grasping, transporting, positioning, and releasing the bowl, causing \texttt{AUC-CoT} to invoke CoT at these moments. During stable intermediate motions, uncertainty remains below the threshold and the policy skips CoT or reuses the existing reasoning context. Compared with entropy, \textit{Action-Uncertainty Metric} produces a more task-aligned activation pattern, avoiding redundant triggers and better capturing moments where reasoning is needed.

\section{Conclusion}

We introduced \texttt{AUC-CoT}, a training-free uncertainty-conditioned framework that selectively invokes Chain-of-Thought reasoning in token-based VLAs. Rather than applying CoT at every control step, \texttt{AUC-CoT} estimates uncertainty from the model’s action token distribution and triggers reasoning only when the policy encounters uncertain or decision-critical action choices. We also proposed \textit{Action-Uncertainty Metric}, which incorporates action space structure to better identify when reasoning is likely to be useful.

Our experiments show that \texttt{AUC-CoT} improves the success–efficiency trade-off of CoT-based VLA policies. Compared with fixed-interval reasoning and entropy-based uncertainty gating, \textit{Action-Uncertainty} conditioned reasoning more effectively identifies steps where reasoning is beneficial, leading to stronger performance under a limited reasoning budget. These results suggest that explicit reasoning in VLA models is not uniformly beneficial and should instead be allocated adaptively.



\textbf{Future Work} \quad Our current formulation is designed for token-based autoregressive VLA policies, but the core concept of our \textit{Action-Uncertainty} metric, measuring uncertainty with respect to distances in the action space, can also be applied to other architectures such as continuous-action and diffusion-based policies. This would allow \texttt{AUC-CoT} to be extended to a broader range of VLA models. We also plan to validate \texttt{AUC-CoT} on real-robot manipulation, where lower inference latency directly benefits closed-loop control. Real-world settings, with noisy sensing and imprecise actuation, may further highlight the value of reasoning only when needed.


\pagebreak
\acknowledgments{This work was carried out in the Carte–IITP Program at Carte, the Centre for Analytics and AI Engineering, University of Toronto, collaborated with LG Electronics, Toronto AI Lab. This work was supported by Institute of Information \& communications Technology Planning \& Evaluation (IITP) grant funded by the Korea government(MSIT) [NO.RS-2022-00143911, AI Excellence Global Innovative Leader Education Program and NO.RS-2021-II211343, Artificial Intelligence Graduate School Program (Seoul National University)], and Carte.}

\bibliography{corl}  

\appendix
\newpage
\section*{Appendix}
\label{appendix}
\section{Overview}

This appendix section provides additional details and analyses supporting the main paper.
We first present the full inference procedure of \texttt{AUC-CoT} in both the one-model and two-model settings.
We then describe implementation and evaluation details, including the evaluation setup, model checkpoints, deployment notes, and threshold calibration procedure.
Next, we provide ablations of \textit{Action-Unceratinty Metric} to examine the contributions of its action-space and temporal components.
We further report DeepThinkVLA results, including DeepThinkVLA baselines and \texttt{AUC-CoT+}, to evaluate whether uncertainty gating remains effective when using a stronger CoT expert beyond ECoT.
Finally, we analyze \textit{Action-Unceratinty Metic} as a failure-score signal, showing that action-space uncertainty is informative for identifying failure-prone task executions.

\section{Full Algorithmic Details}
\label{sec:algorithm}

\begin{algorithm}[h]
\caption{\texttt{AUC-CoT}: Action-Unceratinty-Conditioned CoT Inference}
\label{alg:uncertainty_gated_reasoning}
\begin{minipage}[t]{0.48\textwidth}
\textit{One-Model Setting}
\begin{algorithmic}[1]
\Require One model $\pi$ with base/CoT modes, Observation $o_t$, instruction $I$, Threshold $\tau$, window size $w$, Current mode $\mathrm{mode}_t \in \{\text{base}, \text{CoT}\}$, Base reasoning prompt $r_0$; initialize $r_t \gets r_0$
\State $(a_t, p_t) \gets \pi(o_t, I, r_t; \mathrm{mode}_t)$
\Comment{$p_t$ is the action-token distribution}
\State $u_t \gets \mathrm{ActionUncertainty}(p_t)$
\State $n_t \gets \min(t+1,w)$
\State $U_t \gets \mathrm{LV}_t(u_{t-n_t+1:t})$
\If{$U_t > \tau$}
    \State $\mathrm{mode}_{t+1} \gets \text{CoT}$
    \State $r_{t+1} \gets r_0$
    \Comment{Reset to the base prompt to generate new reasoning}
\Else
    \State $\mathrm{mode}_{t+1} \gets \text{base}$
    \State $r_{t+1} \gets r_t$
    \Comment{Reuse previous reasoning context}
\EndIf
\State Execute $a_t$
\end{algorithmic}
\end{minipage}%
\hfill
\begin{minipage}[t]{0.48\textwidth}
\textit{Two-Model Setting}
\begin{algorithmic}[1]
\Require Two models $\pi_{\mathrm{base}}$ and $\pi_{\mathrm{CoT}}$, Observation $o_t$, instruction $I$, Threshold $\tau$, window size $w$
\State $(a_t^{\mathrm{base}}, p_t) \gets \pi_{\mathrm{base}}(o_t, I)$
\Comment{$p_t$ is the action-token distribution}
\State $u_t \gets \mathrm{ActionUncertainty}(p_t)$
\State $n_t \gets \min(t+1,w)$
\State $U_t \gets \mathrm{LV}_t(u_{t-n_t+1:t})$
\If{$U_t > \tau$}
    \State $(a_t^{\mathrm{CoT}}, \_) \gets \pi_{\mathrm{CoT}}(o_t, I)$
    \State $a_t \gets a_t^{\mathrm{CoT}}$
    \Comment{Use CoT action}
\Else
    \State $a_t \gets a_t^{\mathrm{base}}$
    \Comment{Use base action}
\EndIf
\State Execute $a_t$
\end{algorithmic}
\end{minipage}
\end{algorithm}

Algorithm~\ref{alg:uncertainty_gated_reasoning} summarizes the inference procedure of \texttt{AUC-CoT}.
We consider two deployment settings. In the one-model setting, a single VLA model can operate in either base mode or CoT mode, and \texttt{AUC-CoT} controls whether the VLA model performs new reasoning or reuses previous reasoning for the next time step based on the uncertainty at the current time step.
In the two-model setting, a non-CoT VLA model is used to estimate action uncertainty and produce a default action at every step, while another VLA model with CoT reasoning is triggered only when the uncertainty score exceeds a threshold. 
Both settings share the same gating rule: the action-token distribution is first converted into a scalar \textit{Action-Unceratinty} score, then \textit{local variation} (LV) is applied over a short temporal window to obtain the final trigger score.

\section{Implementation and Evaluation Details}
\label{sec:implementation_evaluation_details}

\subsection{Evaluation Setup}
\label{sec:evaluation_setup}

For the main benchmark table, we evaluate LIBERO-Spatial, LIBERO-Object, LIBERO-Goal, and LIBERO-Long with 50 episodes per task.
For the success--efficiency trade-off analysis, we evaluate on LIBERO-Goal with 20 episodes per task while varying the CoT-gating threshold.
For the qualitative trigger analysis, we compare \textit{Action-Unceratinty} score CoT-gating and entropy CoT-gating on the LIBERO-Goal episode.
Experiments are run on NVIDIA TITAN RTX, NVIDIA RTX 3090, and  NVIDIA H100 GPUs.

\subsection{Model Checkpoints and Implementation Details} \label{sec:model_checkpoints_implementation}

Table~\ref{tab:model_checkpoints} lists the public checkpoints used in our experiments. In the one-model setting, ECoT is used as a CoT model that supports both base mode and CoT mode. In the two-model setting, OpenVLA is used as the non-CoT VLA model, while ECoT and DeepThinkVLA are used as VLA models with CoT reasoning.

\begin{table}[h] \centering \caption{Public checkpoints used in our experiments.} \label{tab:model_checkpoints} \small \setlength{\tabcolsep}{5pt} \begin{tabular}{ll} \toprule Model & Checkpoint \\ \midrule OpenVLA & \path{openvla/openvla-7b-finetuned-libero} \\ ECoT & \path{leepanic/ecot-libero} \\ DeepThinkVLA & \path{yinchenghust/deepthinkvla_libero_cot_rl} \\ \bottomrule \end{tabular} \end{table}

In more detail, for the one-model setting, we implement \texttt{AUC-CoT} on top of ECoT by controlling the reasoning prompt. When the trigger score remains below the threshold, the previously generated reasoning is reused as part of the prompt, and the model generates the next low-level controls conditioned on this fixed reasoning context. When the trigger score exceeds the threshold, we reset the prompt to the base text, allowing the model to generate full reasoning from the high-level plan for the current step. Thus, the model performs reasoning from the high-level plan before generating the subsequent low-level action primitive.

In the two-model setting, OpenVLA is evaluated at every control step, and its action-token distribution is used for CoT gating. When the trigger score exceeds the threshold, the CoT expert is invoked. For ECoT, the expert produces the action for the current control step. For DeepThinkVLA, which predicts chunked actions, a single invocation produces a 10-step low-level action chunk. We execute the generated chunk and then return control to OpenVLA, which resumes step-wise action prediction and uncertainty computation for subsequent gating decisions. Thus, OpenVLA remains the default policy, while the CoT expert is used only for triggered steps or triggered action chunks.

We suggest two GPU placement strategies for the two-model setting. If GPU memory is sufficient ($>40$ GB), the base model, OpenVLA, and the VLA model that performs CoT reasoning can be loaded onto the same GPU. Otherwise, the base VLA model and the CoT VLA model can be placed on separate GPUs. This placement choice only affects memory usage and system-level communication overhead; the gating rule and executed actions are unchanged.

\subsection{Threshold Calibration}
\label{sec:threshold_calibration}

For both entropy-gated CoT and \texttt{AUC-CoT}, we use a local variation window size of $w=5$.
The initial threshold is calibrated using 20 calibration episodes per task, corresponding to 200 episodes per LIBERO suite.
We first run the non-CoT VLA model, compute the temporal trigger score at each step, and construct score lists.
We then truncate the score lists to the minimum episode length of each suite and pool the remaining scores across episodes and timesteps to compute empirical quantiles.
The empirical 80th percentile of the pooled scores is used as the initial threshold.

For the main benchmark table, we perform a local search around this initial threshold, keeping the CoT ratio near 0.2, and report the highest task success rate.
The same procedure is applied to both entropy-based CoT gating and \texttt{AUC-CoT}.
For the success--efficiency trade-off analysis, we similarly compute ten empirical quantiles of the pooled calibration scores and use them as thresholds.
This produces different CoT ratios and allows us to plot task success as a function of reasoning frequency.

\section{\texttt{AUC-CoT} with DeepThinkVLA}
\label{sec:deepthink}

\subsection{Baseline}
\label{sec:deepthink_baseline}

The main paper reports \texttt{AUC-CoT+}, which replaces the ECoT expert with DeepThinkVLA in the two-model setting.
This experiment shows that \texttt{AUC-CoT} is not tied to a particular CoT expert; rather, it can be combined with any CoT reasoning model via \textit{Action-Unceratinty Metric} as a general routing signal.
Here, we provide the corresponding DeepThinkVLA-based baseline results to complete the comparison.
Table~\ref{tab:dtvla} reports the results across LIBERO task suites.

DeepThinkVLA predicts chunked low-level actions with a default chunk size of 10.
Thus, one invocation of DeepThinkVLA produces actions for the next 10 control steps.
In this section, we define the CoT ratio with respect to the possible DeepThinkVLA invocation points.
Therefore, invoking DeepThinkVLA at every possible chunk boundary is denoted as a CoT ratio of 1.0.
In terms of the original single-step control horizon, this corresponds to invoking the CoT model once every 10 environment steps.
For example, a CoT ratio of 0.2 in this section means that DeepThinkVLA is invoked at 20\% of possible chunk boundaries, which corresponds to approximately $0.2 \times 0.1 = 0.02$ of all single-step control timesteps.

This definition should be distinguished from the token-based CoT setting in the main experiments, where the CoT model predicts a single-step action.
Moreover, because DeepThinkVLA amortizes its reasoning cost over a 10-step action chunk, its latency per environment step can be comparable to that of OpenVLA.
As a result, mixing OpenVLA and DeepThinkVLA may not lead to a large apparent latency reduction when latency is measured per step.
The main purpose of this experiment is therefore not to maximize latency gains, but to verify that \texttt{AUC-CoT} can route to a substantially different CoT expert without additional training.
In particular, the CoT expert can differ from the base non-CoT policy in architecture, action representation, and prediction horizon, including autoregressive, diffusion, or flow-matching models; discrete or continuous actions; and single-step or multi-step action generation.

\begin{table}[h]
    \centering
    \caption{
    LIBERO benchmark results across task suites for the DeepThinkVLA-based setting.
    Latency is measured in ms/step.
    For DeepThinkVLA, the CoT ratio is measured with respect to possible chunk-level invocation points.
    Best results among routing-based methods are shown in \textbf{bold}.
    }
    \label{tab:dtvla}
    \resizebox{0.9\textwidth}{!}{%
    \begin{tabular}{l|cccc|c|c|c}
        \toprule
        Method & Spatial & Object & Goal & Long & Avg. & CoT Ratio & Latency \\
        \midrule
        DeepThinkVLA
        & 0.946 & 0.990 & 0.958 & 0.942 & 0.959 & 1.0 & 145 \\

        Fixed-Interval (5-Step)
        & 0.904 & 0.938 & 0.872 & 0.656 & 0.843 & $\sim$0.2 & 217 \\

        Entropy-Gated
        & 0.884 & 0.930 & 0.888 & 0.724 & 0.857 & $\sim$0.3 & 232 \\

        \rowcolor{gray!12}
        \textbf{\texttt{AUC-CoT+}}
        & \textbf{0.920} & \textbf{0.976} & \textbf{0.906} & \textbf{0.776} & \textbf{0.895} & $\sim$0.3 & 226 \\
        \bottomrule
    \end{tabular}%
    }
\end{table}

\subsection{Metric Ablations}
\label{sec:metric_ablation}

We ablate the components of \textit{Action-Unceratinty Metric} on LIBERO-Goal with 50 episodes per task.
For each action-token position $k$ at time step $t$, let $m_{t,k}$ be the dominant action bin and $m'*{t,k}$ be the strongest competing bin outside a local radius $r$.
We define Far Mass (FM) and Peak Distance (PD) as

\begin{equation} \mathrm{FM}_{t,k} = \sum_{i\in\mathcal{V}} p_{t,k}(i)\mathbf{1}\{|i-m_{t,k}|>r\}, \qquad \mathrm{PD}_{t,k} = |m_{t,k}-m'_{t,k}|. \end{equation}

FM measures how much probability is assigned away from the dominant action mode, while PD measures how far the strongest competing action mode is in action-bin space.
Their product gives the instantaneous action-aware score $u_t$ at time step $t$:
\begin{equation} u_t^{\mathrm{FM}\times\mathrm{PD}} = \sum_{k=1}^{K} \mathrm{FM}_{t,k}\mathrm{PD}_{t,k}. \end{equation}

We also evaluate \textit{local variation} (LV), which converts an instantaneous uncertainty sequence into a temporal trigger score:
\begin{equation} U_t = \frac{1}{n_t-1} \sum_{j=t-n_t+2}^{t} |u_j-u_{j-1}|, \qquad n_t=\min(t+1,w), \end{equation}

with $U_0=0$.
The final \textit{Action-Unceratinty Metric} used by \texttt{AUC-CoT} is $U_{\mathrm{FM}\times\mathrm{PD}+\mathrm{LV}}$, which applies LV to the FM$\times$PD score.

\begin{table}[h] 
    \centering 
    \caption{ 
        Ablation study of \textit{Action-Unceratinty Metric} on LIBERO-Goal. Best result among measured variants is shown in \textbf{bold}. } 
        \label{tab:metric_ablation_goal} 
        \small 
        \setlength{\tabcolsep}{5pt} 
        \begin{tabular}{lcccc} 
            \toprule 
            \multirow{2}{*}{Metric} 
            & \multicolumn{3}{c}{Component} 
            & \multirow{2}{*}{SR (\%)} \\ 
            \cmidrule(lr){2-4} 
            & Far mass & Peak dist. & LV & \\ 
            \midrule 
            $U_{\mathrm{FM+LV}}$ & \checkmark & -- & \checkmark & 81.0 \\ $U_{\mathrm{PD+LV}}$ & -- & \checkmark & \checkmark & 77.0 \\ $U_{\mathrm{FM}\times\mathrm{PD}+\mathrm{LV}}$ (Ours) & \checkmark & \checkmark & \checkmark & \textbf{81.4} \\ 
            \bottomrule \end{tabular} 
    \end{table}

Table~\ref{tab:metric_ablation_goal} shows that combining probability mass, action-bin distance, and temporal variation gives the best measured result.
FM+LV reaches an 81.0\% success rate, while PD+LV reaches 77.0\%.
The full $U_{\mathrm{FM}\times\mathrm{PD}+\mathrm{LV}}$ score achieves 81.4\%, supporting our design choice for \textit{Action-Unceratinty Metric}.

\begin{figure}[h]
    \centering
    \includegraphics[width=1.0\linewidth]{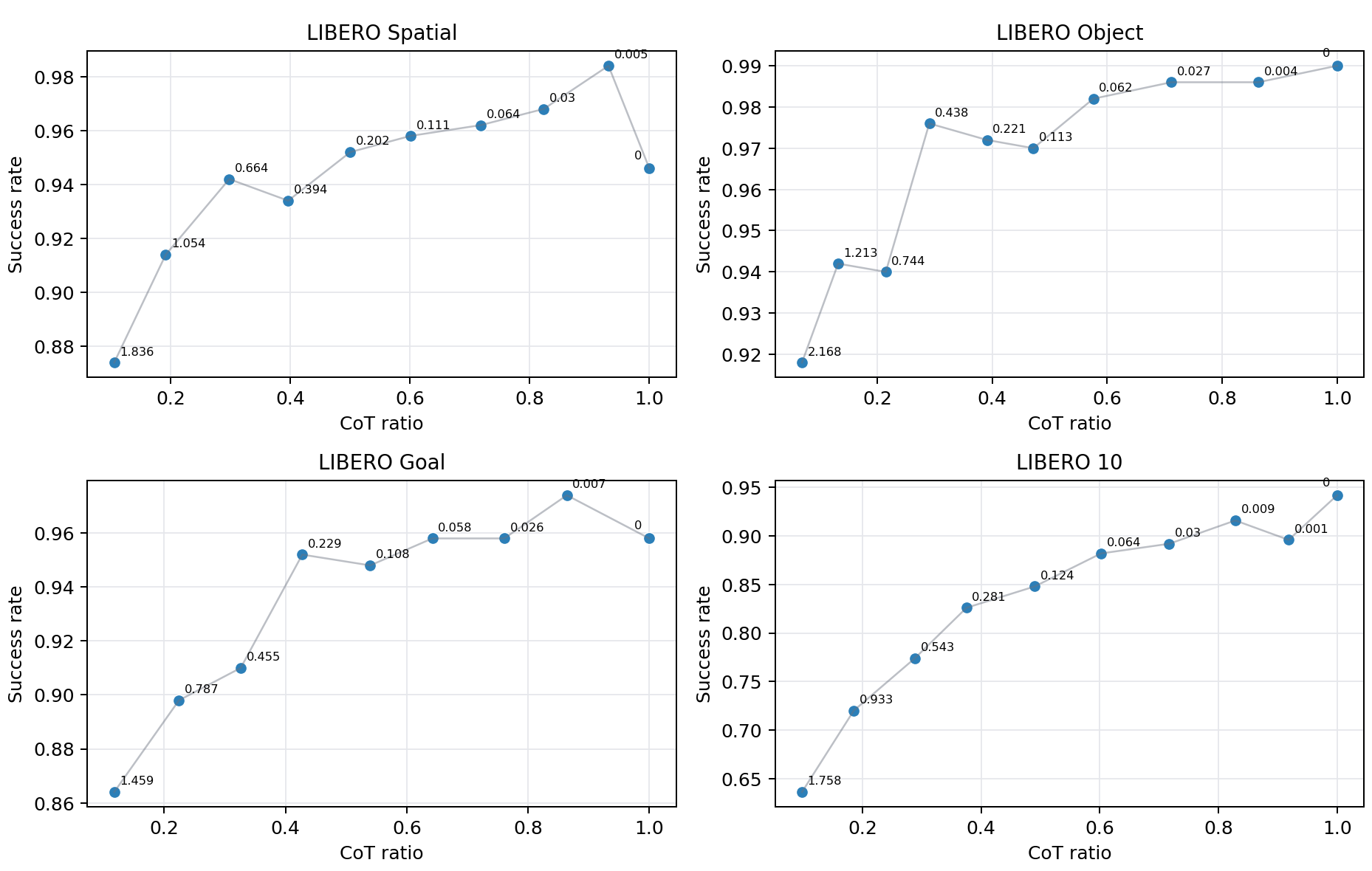}
    \caption{
    Threshold-sweeping analysis of \texttt{AUC-CoT+} success rate over CoT ratio.
    Since DeepThinkVLA is used as the CoT VLA model and it produces a 10-step action chunk per invocation, the actual fraction of single-step control timesteps that invoke CoT reasoning is approximately $0.1$ times the reported CoT ratio.
    }
    \label{fig:threshold_analysis_deepthink}
\end{figure}

\subsection{Success--Efficiency Trade-off}
\label{sec:deepthink_success_efficiency}

We further evaluate the success--efficiency trade-off in the \texttt{AUC-CoT+} setting.
Figure~\ref{fig:threshold_analysis_deepthink} shows the threshold-sweeping analysis across different CoT ratios.
Since DeepThinkVLA achieves strong performance when invoked at every possible chunk boundary, with a default chunk size of $10$, the success rate generally increases as the chunk-level CoT ratio increases.
However, the results show that uncertainty-based routing can preserve strong performance while substantially reducing the frequency of DeepThinkVLA invocations.
For example, a CoT ratio of 0.2 corresponds to invoking DeepThinkVLA for only about 2\% of the original single-step control timesteps, because each DeepThinkVLA invocation produces a 10-step action chunk.
Note that the success-rate trend across CoT ratios may differ with other chunk sizes for DeepThinkVLA.

We note that the latency benefit in this setting can appear smaller than in the single-step CoT setting, since DeepThinkVLA amortizes its reasoning cost over a multi-step action chunk and therefore has a per-step latency comparable to OpenVLA.
The key result is instead that \texttt{AUC-CoT} can maintain performance while reducing CoT invocation frequency, even when the CoT expert is a stronger chunk-based model with a different prediction interface from the base non-CoT policy.
This supports the generality of \textit{Action-Unceratinty Metric} as a training-free routing signal for heterogeneous CoT experts.

\section{Failure-Detection Analysis of \textit{Action-Unceratinty Metric}}
\label{sec:failure_detection_analysis}

We further analyze whether the proposed \textit{Action-Unceratinty Metric} provides a meaningful signal for identifying failure-prone task executions.
This analysis is complementary to the main AUC-CoT evaluation: rather than measuring final task success after invoking CoT reasoning, we evaluate whether different uncertainty scores can rank failed trajectories above successful ones.
Following the failure-score evaluation protocol of Gu et al.~\cite{gu2025safemultitaskfailuredetection}, we directly compare scalar uncertainty scores computed from the action-token distribution, without training an additional failure detector.

For each task execution, a timestep-level uncertainty score $u_t$ is converted into a trajectory-level failure score by taking the maximum score up to a task-specific evaluation horizon:
\begin{equation}
S_{\mathrm{traj}}
=
\max_{t \le T_{\mathrm{task}}} s_t .
\end{equation}
We set $T_{\mathrm{task}}$ to the minimum trajectory length for each task.
This controls for length bias in LIBERO, where successful executions can terminate earlier than failed executions.
For each metric, we evaluate two temporal forms of the score: the instantaneous score,
\begin{equation}
s_t = u_t,
\end{equation}
and the temporally accumulated score,
\begin{equation}
s_t = \sum_{j=1}^{t} u_j .
\end{equation}
We report the form that achieves the higher mean ROC-AUC on the seen-task evaluation split.
The same selection rule is applied to all metrics.

We compare against four uncertainty baselines for token-based models: maximum and average negative log probability of the selected action tokens, and maximum and average token entropy.
We also report two action-aware scores.
$U_{\mathrm{PD}}$ measures the distance between competing action modes in the discretized action-token space.
$U_{\mathrm{FM}\times\mathrm{PD}+\mathrm{LV}}$ denotes the proposed \textit{Action-Unceratinty Metric}.

We evaluate two settings: a full 4-suite setting, consisting of LIBERO-Spatial, LIBERO-Object, LIBERO-Goal, and LIBERO-10, and a LIBERO-10-only setting, which is closest to the failure-detection setting of Gu et al.~\cite{gu2025safemultitaskfailuredetection}.

For both settings, we use OpenVLA as the base model and the three task-ID splits from each LIBERO suite as the environments.

For each split, seen-task trajectories are divided into 60\% training and 40\% evaluation subsets, while unseen tasks are held out for evaluating generalization.

\begin{table}[h]
\centering
\caption{
Trajectory-level failure-score ROC-AUC on OpenVLA LIBERO executions.
Each trajectory is scored by the maximum uncertainty score up to the task-specific minimum trajectory horizon.
Seen and unseen ROC-AUC are averaged over three task-id splits.
Results are reported in percentage points.
FM, PD, and LV denote far mass, peak distance, and local variation, respectively.
Best results within each setting are shown in \textbf{bold}, and second-best results are \underline{underlined}.
}
\label{tab:failure_auc}
\small
\setlength{\tabcolsep}{5.5pt}
\begin{tabular}{lcccc}
\toprule
\multirow{2}{*}{Metric}
& \multicolumn{2}{c}{OpenVLA LIBERO 4-suite}
& \multicolumn{2}{c}{OpenVLA LIBERO-10} \\
\cmidrule(lr){2-3} \cmidrule(lr){4-5}
& Seen $\uparrow$
& Unseen $\uparrow$
& Seen $\uparrow$
& Unseen $\uparrow$ \\
\midrule
Max token prob.
& $67.89$
& $65.31$
& $57.62$
& $54.15$ \\

Avg. token prob.
& $68.10$
& $65.92$
& $55.15$
& $55.49$ \\

Max token entropy
& $68.33$
& $65.90$
& $\underline{57.86}$
& $53.34$ \\

Avg. token entropy
& $68.45$
& $66.43$
& $53.37$
& $51.72$ \\

$U_{\mathrm{PD}}$
& $\mathbf{70.98}$
& $\mathbf{70.08}$
& $56.41$
& $\mathbf{65.80}$ \\

\rowcolor{gray!12}
$U_{\mathrm{FM}\times\mathrm{PD}+\mathrm{LV}}$ (\textit{Action-Unceratinty Metric})
& $\underline{68.49}$
& $\underline{67.75}$
& $\mathbf{58.02}$
& $\underline{57.99}$ \\
\bottomrule
\end{tabular}
\end{table}

Table~\ref{tab:failure_auc} reports the trajectory-level failure-score ROC-AUC.
On the 4-suite evaluation, $U_{\mathrm{PD}}$ achieves the highest seen and unseen ROC-AUC, indicating that the distance between competing action modes is informative for distinguishing failed and successful task executions.
The full \textit{Action-Unceratinty Metric}, $U_{\mathrm{FM}\times\mathrm{PD}+\mathrm{LV}}$, obtains the second-best performance in both seen and unseen columns.
It also improves over the strongest other uncertainty baseline on unseen tasks, increasing ROC-AUC from $66.43\%$ to $67.75\%$.
On LIBERO-10, \textit{Action-Unceratinty} score achieves the best seen ROC-AUC, while $U_{\mathrm{PD}}$ achieves the best unseen ROC-AUC.

Overall, these results suggest that action-space geometry contains useful information that is not captured by generic token probability or entropy alone. We emphasize that this analysis serves as a diagnostic evaluation of the uncertainty scores, rather than a proposal for a standalone failure-detection method. Specifically, we do not train or deploy an additional failure detector; instead, we examine whether the uncertainty signal used by \texttt{AUC-CoT} correlates with failure-prone task executions. The observed ranking performance provides additional support for using \textit{Action-Unceratinty Metric} as an online reasoning trigger, since ambiguity between distinct action modes tends to appear more often in executions that ultimately fail.

\end{document}